\pdfoutput=1

\documentclass[10pt,twocolumn,letterpaper]{article}

\usepackage[pagenumbers]{cvpr} 

\usepackage{booktabs}
\usepackage{graphicx}
\usepackage{multirow}
\usepackage{subcaption}
\usepackage{amssymb}

\definecolor{cvprblue}{rgb}{0.21,0.49,0.74}
\usepackage[pagebackref,breaklinks,colorlinks,allcolors=cvprblue]{hyperref}

\def\confName{CVPR}
\def\confYear{2027}
\newcommand{\ed}[1]{#1}

\title{CodecSplat: Exploiting Video-Coding References for Online Dynamic Gaussian Splatting}

\author{
Hao Feng$^{1}$ \quad
Jingyu Hu$^{2}$ \quad
Ka-Hei Hui$^{3}$ \quad
Kun Zhou$^{4}$ \quad
Ruihui Li$^{5}$ \quad
Zhengzhe Liu$^{1*}$ \\[4pt]
$^{1}$Lingnan University \quad
$^{2}$The Chinese University of Hong Kong \quad
$^{3}$Autodesk \\
$^{4}$Shenzhen University \quad
$^{5}$Hunan University \\[2pt]
{\small $^{*}$Corresponding author.}
}

\begin{document}
\maketitle
\begin{abstract}
Online dynamic scene reconstruction updates a 3D Gaussian scene frame by frame from multi-view videos under a tight per-frame time budget. At each frame, it must decide which Gaussians to update, how existing Gaussians move, and how new Gaussians are initialized. We observe that video codecs already answer these questions in 2D: when compressing a frame, a codec records which blocks cannot be predicted from earlier frames, where each block moved from, and which earlier content it refers to. Since multi-view videos are usually transmitted in compressed form, this information is available at decoding time with almost no extra computation. We present CodecSplat, which turns these codec records into 3D Gaussian updates through three contributions: (1) codec-evidence-driven update allocation, which uses prediction errors and coding modes to select Gaussians in regions that earlier frames cannot explain; (2) multi-view verified motion initialization, which combines per-view codec motion vectors into reliable 3D Gaussian displacements and rejects geometrically inconsistent views; and (3) codec reference-aware densification, which follows codec references to earlier Gaussians and initializes new Gaussians from their moved positions. Experiments on N3DV and Meet Room show that CodecSplat achieves state-of-the-art rendering quality with faster per-frame updates, without relying on optical-flow networks.
\end{abstract}    
\section{Introduction}
\label{sec:introduction}

Online dynamic scene reconstruction updates a 3D scene
representation frame by frame from streaming multi-view
videos under a tight per-frame time budget.
3D Gaussian Splatting (3DGS)~\cite{kerbl2023} provides an
efficient explicit representation for this setting.
At each frame, an online method must decide 
which Gaussians
to update, how existing Gaussians move, and how new Gaussians
should be initialized for newly revealed content, while
keeping stable regions intact.

Existing methods 
\ed{make} these decisions through motion
modeling and selective updates.
3DGStream~\cite{sun2024} learns per-frame Gaussian
transformations and adds new Gaussians incrementally,
QUEEN~\cite{girish2024} reduces update costs through sparse
attribute residuals, HiCoM~\cite{gao2024} exploits
hierarchical motion coherence, and MoRGS~\cite{lee2026}
introduces optical-flow guidance for per-Gaussian updates.
These methods show that temporal motion information is
essential, but they obtain it either through per-frame
optimization or through additional learned motion networks.
Meanwhile, in practical streaming systems, multi-view videos
are usually stored and transmitted in a compressed form 
\ed{(codec),}
and
\ed{all frames} must be decoded 
\ed{first for the reconstruction task}.
This raises a natural question:
\emph{can the information produced by video coding itself
guide online 3D reconstruction?}

Our key observation is that a video codec faces a very
similar problem in 2D. To compress a new frame, it reuses
earlier frames as much as possible: for each block, it
searches for where the block came from (a motion vector),
records which earlier content it refers to (a reference),
and switches to intra coding or leaves a large residual
when no good prediction exists.
These records directly
correspond to the three decisions of online \ed{3D} reconstruction:
what has changed, how content moves, and where new content
comes from.
Codec information has previously been exploited for
compressed-domain video understanding~\cite{wu2018coviar}
and for dense matching in static 3DGS~\cite{zouein2026av1gs},
but not \ed{within} the continual update loop of dynamic
reconstruction. \ed{However,} using it there is non-trivial: codec records
are made in 2D, independently for each view, and for
compression rather than geometric accuracy. A motion vector
that predicts pixels well may not reflect true 3D motion,
and different views may disagree.
The key challenge is therefore to \emph{turn these 2D,
per-view codec records into reliable 3D Gaussian updates}.

To this end, we present \textbf{CodecSplat}, which uses each
type of codec record to make one of the three decisions.
First, to decide which Gaussians to update, we measure how
poorly each block is predicted from earlier frames, combine
this with coding modes, and select Gaussians that fall into
poorly predicted regions across multiple views.
Second, to decide how Gaussians move, we treat codec motion
vectors as candidate correspondences rather than true motion,
combine the vectors from different views into a single 3D
displacement per Gaussian, and discard views that are
geometrically inconsistent with it.
Third, to decide how to initialize new Gaussians, we follow
codec references back to the earlier Gaussians that the new
content corresponds to, move them with their verified 3D
motion, and create new Gaussians from them instead of
copying current ones.
These three steps build on one another: the selected
Gaussians define where motion is estimated and where
densification is allowed, and the verified motion is
reused to propagate earlier Gaussians during densification.
As a result, CodecSplat reuses temporal information from
video decoding throughout the update loop, without
auxiliary optical-flow or segmentation networks.

Experiments on N3DV and Meet Room show that CodecSplat achieves
state-of-the-art rendering quality while substantially reducing
per-frame training time compared with the motion-guided
baseline MoRGS~\cite{lee2026}. Ablations further confirm that
each type of codec record contributes to its corresponding
decision.

Our main contributions are summarized as follows:
\begin{enumerate}
    \item \textbf{Codec-evidence-driven update allocation.}
    We use codec prediction errors and coding modes to find
    regions that earlier frames cannot explain, and select
    the corresponding Gaussians through multi-view voting.

    \item \textbf{Multi-view verified motion initialization.}
    We convert per-view codec motion vectors into reliable
    3D Gaussian displacements through reliability-weighted
    multi-view estimation and rejection of geometrically
    inconsistent views.

    \item \textbf{Codec reference-aware Gaussian densification.}
    We use codec references to associate new content with
    earlier Gaussians, and initialize new Gaussians from
    their motion-propagated positions.
\end{enumerate}
\section{Related Work}

\subsection{Online Dynamic Scene Reconstruction}

3D Gaussian Splatting (3DGS)~\cite{kerbl2023} provides an
efficient explicit representation with differentiable rendering,
making it a strong foundation for fast dynamic scene reconstruction.
Online dynamic reconstruction builds on such representations by
reusing the previous scene state and incrementally adapting it to
incoming observations under a limited per-frame budget.
StreamRF~\cite{streamrf} performs incremental updates on
grid-based radiance fields, while 3DGStream~\cite{sun2024},
QUEEN~\cite{girish2024}, and HiCoM~\cite{gao2024} reduce
inter-frame update costs through Gaussian motion modeling, sparse
attribute residuals, and hierarchical coherent motion,
respectively. ReRF~\cite{Wang_2023_CVPR} and 4DGC~\cite{fourdgc} compress dynamic scene representations for streaming free-viewpoint video. More recent methods address reconstruction latency and temporal
consistency. Instant Gaussian Stream~\cite{yan2025igs}
accelerates streaming reconstruction through learned multi-view
motion features, and OR$^2$~\cite{yun2025or2} improves temporal
consistency under spatiotemporally inconsistent observations.
These works decide which Gaussians to update and how they move
through optimization or learned motion models, whereas CodecSplat
derives these decisions from records already produced during
video decoding.

\subsection{Motion-Guided Gaussian Reconstruction}

Motion priors have been widely explored to regularize the temporal
evolution of dynamic Gaussian representations~\cite{guo2024motionaware3dgaussiansplatting}. Existing methods
model scene dynamics through persistent Gaussian
trajectories~\cite{luiten2023dynamic}, deformation
fields~\cite{wu2024fourDGS,yang2024deformable}, or sparse control
points~\cite{huang2024scgs}.
Another line of work directly introduces image-space motion
observations into Gaussian reconstruction.
GaussianFlow~\cite{gao2024gaussianflow} connects projected pixel
motion with 3D Gaussian dynamics, while 4D Gaussian Splatting
SLAM~\cite{li2025fourDGSslam} and
Flow4DGS-SLAM~\cite{wang2026flow4dgsslam} use optical flow for
dynamic-region modeling and motion propagation.
In the online setting, MoRGS~\cite{lee2026} uses optical-flow
motion masks and per-Gaussian motion confidence to guide updates
under a limited optimization budget.
These methods show that explicit motion correspondences reduce
ambiguities in purely photometric optimization.
Unlike optical flow, codec motion vectors require no extra network
inference, but they are blockwise and chosen for compression rather
than physical accuracy~\cite{zouein2025av1flow}; CodecSplat
therefore treats them only as candidates and verifies them across
views.

\subsection{Video Coding Priors for Vision and 3D Reconstruction}

Predictive video coding exposes temporal information through
motion vectors, prediction residuals, reference relationships, and
coding modes~\cite{2003Overview}. Compressed-domain vision has reused such signals for
action recognition~\cite{wu2018coviar,shou2019dmc,Chen2021MMViTMV}, object
detection~\cite{wang2019compressedDetection}, video object
segmentation~\cite{xu2022compressedVOS}, and quality
enhancement~\cite{zhu2024cpga} without recomputing dense temporal
features. These studies also note that codec motion vectors can be
noisy, blockwise, and inconsistent with true
motion~\cite{shou2019dmc,zouein2025av1flow}, since they are
optimized for rate--distortion efficiency.

Codec-derived motion has also been explored for 3D geometry.
Turner et al.~\cite{turner2022mvSfm} use H.264 motion vectors to
build correspondences for Structure-from-Motion, and Zouein et
al.~\cite{zouein2025av1} use AV1 motion vectors for fast dense
feature matching, filtering unreliable vectors through track
consistency. More recently, AV1 motion vectors have been used to
obtain denser SfM initialization for static
3DGS~\cite{zouein2026av1gs}.
These works use codec motion as one-off correspondences for static
reconstruction. CodecSplat instead uses multiple coding records
inside the continual update loop of dynamic reconstruction, each
for a different update decision.
\section{Method}
\label{sec:method}

\begin{figure*}[t]
    \centering
    \includegraphics[width=\textwidth]{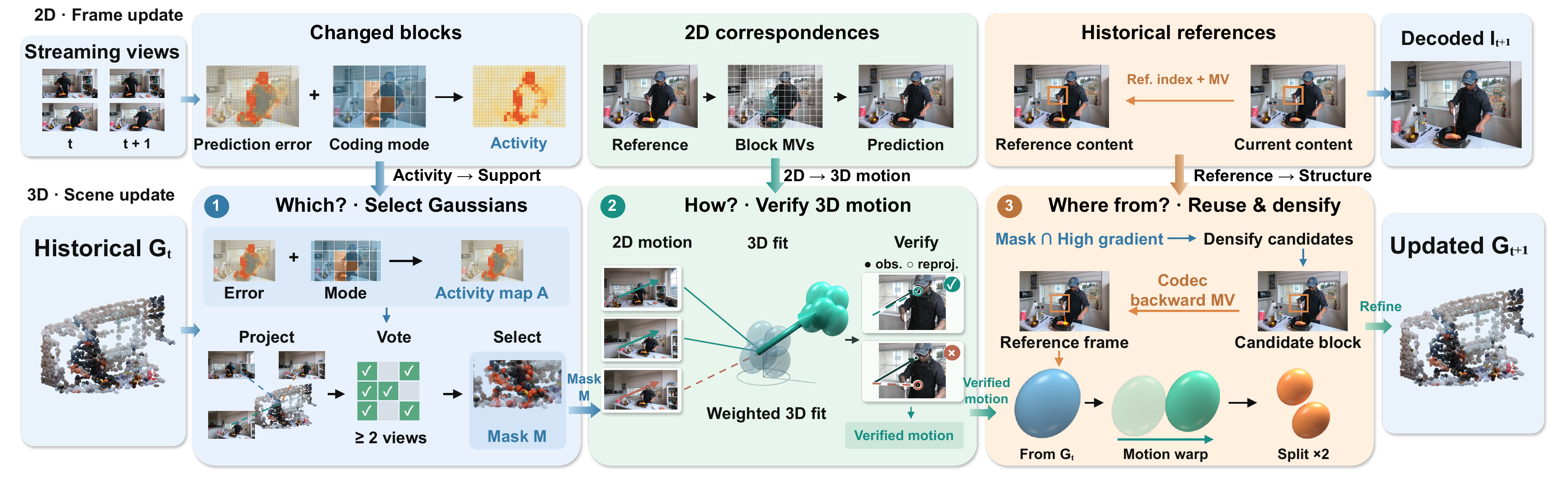}
    \caption{\textbf{Overview of CodecSplat.}
    CodecSplat turns 2D coding cues into three decisions for updating $G_t$.
    \textbf{(1) Which Gaussians to update?}
    Prediction errors and coding-mode cues guide multi-view voting to select Gaussians.
    \textbf{(2) How do they move?}
    Multi-view fitting and geometric verification turn block motion vectors into initial 3D displacements.
    \textbf{(3) Where do new Gaussians come from?}
    Codec references link densification candidates to historical Gaussians, whose motion-propagated positions initialize new Gaussians.
    Refinement against the decoded views yields $G_{t+1}$.}
    \label{fig:overview}
\end{figure*}

\subsection{Overview}
\label{sec:overview}

Let $\mathcal{G}_t$ denote the Gaussian scene at time $t$, and
$\mathcal{I}_{t+1}=\{I_{t+1}^{v}\}_{v\in\mathcal{V}}$ the incoming
images from the camera set $\mathcal{V}$. Our goal is to update
$\mathcal{G}_t$ into $\mathcal{G}_{t+1}$ within a small per-frame
budget.

\paragraph{Coding records.}
By default, we use the H.264/AVC bitstreams provided by the datasets,
in which inter-coded blocks in frame $t+1$ reference frame $t$.
During decoding, we read three records for every block $b$ in view
$v$: its backward motion vector $\mathbf{m}_b^v$, which points from
frame $t{+}1$ to its reference position in frame $t$; its coding
mode (inter or intra); and, implicitly through $\mathbf{m}_b^v$, its
reference location. We also keep the decoded luma images $Y_t^v$
and $Y_{t+1}^v$.

\paragraph{Three decisions.}
CodecSplat uses each record for one update decision
(Fig.~\ref{fig:overview}):
\begin{itemize}
    \item \textbf{Which Gaussians to update} (Sec.~\ref{sec:which}):
    blocks that are poorly predicted from frame $t$ mark changing
    content, and cross-view voting turns them into an update set.
    \item \textbf{How they move} (Sec.~\ref{sec:how}):
    motion vectors from multiple views are lifted into one verified
    3D displacement per Gaussian.
    \item \textbf{Where new Gaussians come from}
    (Sec.~\ref{sec:where}): codec references point back to the
    historical Gaussians that new content corresponds to.
\end{itemize}
The three decisions are then used in a short per-frame optimization
(Sec.~\ref{sec:optim}).

\subsection{Which Gaussians to Update}
\label{sec:which}

Scene changes are usually local, and updating all Gaussians wastes
the budget and may disturb stable regions. We therefore locate
changing content from how well frame $t$ predicts frame $t{+}1$.

\paragraph{Block activity.}
For each inter-coded block $b$ in view $v$, we compute its
mean absolute prediction residual from the reconstructed
luma residual $e_b^v$ available during decoding:
\begin{equation}
    r_b^v = \frac{1}{|b|}\sum_{p\in b} \left|e_b^v(p)\right|.
\end{equation}
A large $r_b^v$ means that even the best match in frame $t$ cannot
explain the block. The coding mode gives a second cue: the encoder
switches to intra coding when no good temporal match exists.
We combine the two into a block activity score
\begin{equation}
a_b^{v}=\omega_r\,\bar{r}_b^{v}+\omega_\eta\,\eta_b^{v},
\label{eq:activity}
\end{equation}
where $\bar{r}_b^{v}\in[0,1]$ is $r_b^v$ normalized within view $v$,
$\eta_b^v=1$ for intra-coded blocks and $0$ otherwise, and
$\omega_r,\omega_\eta$ are weights.
Assigning each pixel the score of its block gives an activity map
$A^{v}$.

\paragraph{Cross-view voting.}
A high-activity region in one view may come from texture, occlusion,
or appearance change rather than scene motion. We therefore select
Gaussians that are active in several views. Each Gaussian $i$ with
center $\boldsymbol{\mu}_i$ receives the score
$s_i^v=A^{v}(\pi_v(\boldsymbol{\mu}_i))$ in view $v$, where $\pi_v$
is the camera projection. Each view nominates its top-$K$ Gaussians.
To reduce the influence of spurious votes from individual views,
we include a Gaussian in the update set only if at least
$K_{\min}$ views nominate it:
\begin{equation}
M_i
=
\mathbb{1}\!\left[
\textstyle\sum_{v}
\mathbb{1}\!\left[i\in\operatorname{TopK}(s^{v},K)\right]
\geq K_{\min}
\right].
\label{eq:support}
\end{equation}
The update set $\{i:M_i=1\}$ decides which Gaussians are allowed to
move and change (Sec.~\ref{sec:optim}) and where densification may
happen (Sec.~\ref{sec:where}).

\subsection{How Gaussians Move}
\label{sec:how}

For each Gaussian in the update set, we estimate an initial 3D
displacement from codec motion vectors. Two issues prevent using the
vectors directly: they are chosen for compression rather than
physical accuracy, and independently coded views may disagree.
We address them by weighting each view by its prediction quality and
by rejecting views that are inconsistent with the others.

\paragraph{Weighted lifting.}
In each view $v$, we use the motion vector of an inter-coded block in frame $t+1$ to locate its reference region in frame $t$. For a Gaussian $i$ whose projected center $\pi_v(\boldsymbol{\mu}_i)$ lies in this region, we subtract the block's reference position from its current position to obtain the candidate image displacement $\mathbf{d}_i^v$.

For a small 3D displacement $\mathbf{u}$, the induced image motion is
approximately $J_i^v\mathbf{u}$, where
$J_i^v=\partial\pi_v/\partial\boldsymbol{\mu}\,|_{\boldsymbol{\mu}_i}$
is the projection Jacobian. We find the displacement that best
explains all views:
\begin{equation}
\mathbf{u}_i
=
\arg\min_{\mathbf{u}}
\sum_{v}
w_i^v
\left\|J_i^v\mathbf{u}-\mathbf{d}_i^v\right\|_2^2
+\lambda\,\|\mathbf{u}\|_2^2,
\label{eq:lift}
\end{equation}
which has the closed-form solution
$\mathbf{u}_i=(H_i+\lambda I)^{-1}\sum_v w_i^v (J_i^v)^\top\mathbf{d}_i^v$
with $H_i=\sum_v w_i^v (J_i^v)^\top J_i^v$.
The small damping term $\lambda$ keeps the solution stable when the
views are nearly parallel.

The weight $w_i^v$ reflects how much we trust each vector.
Here the prediction error plays the opposite role to
Sec.~\ref{sec:which}: a block that is predicted well from frame $t$
is likely to carry a meaningful motion vector. We therefore set
\begin{equation}
w_i^v=\mathbb{1}\!\left[\text{block is inter-coded}\right]\,
\exp\!\left(-\bar{r}_i^{v}/\sigma_r\right),
\label{eq:weight}
\end{equation}
where $\bar{r}_i^v$ is the normalized error of the block and
$\sigma_r$ is a temperature.

\paragraph{Cross-view verification.}
A few wrong vectors can still bias $\mathbf{u}_i$. We project
$\mathbf{u}_i$ back into every view and keep only the views it
explains:
\begin{equation}
\mathcal{C}_i
=
\left\{
v:\;w_i^v>0,\;
\left\|J_i^v\mathbf{u}_i-\mathbf{d}_i^v\right\|_2\leq\tau_\pi
\right\}.
\label{eq:consistent}
\end{equation}
We then re-solve Eq.~\eqref{eq:lift} over $\mathcal{C}_i$ only.
If at least two views remain, the Gaussian is marked as
\emph{verified}, and its displacement is shrunk and clipped for
safety:
\begin{equation}
\mathbf{u}_i^{\mathrm{codec}}
=
\operatorname{clip}\!\left(\kappa\,\mathbf{u}_i^{\star},\,\rho\right),
\label{eq:clip}
\end{equation}
where $\mathbf{u}_i^{\star}$ is the re-solved displacement,
$\kappa\in(0,1]$ is a shrink factor, and $\operatorname{clip}$
limits the norm to $\rho$.
Otherwise, and for all Gaussians outside the update set, we set
$\mathbf{u}_i^{\mathrm{codec}}=\mathbf{0}$, \ie, they start from
their previous position.

\subsection{Where New Gaussians Come From}
\label{sec:where}

Moving existing Gaussians cannot explain everything: content may
become visible, or existing Gaussians may be too coarse after motion.
Standard densification~\cite{kerbl2023} adds Gaussians by cloning or
splitting the current parent with large screen-space gradients.
In a dynamic scene, however, the parent may have been dragged or
stretched during optimization, so its position is a poor start for
new structure. The codec offers a better clue: the reference
position tells us \emph{which content in frame $t$} the new pixels
came from.

\paragraph{Densification candidates.}
We consider Gaussians in the update set whose accumulated
screen-space position gradient $\bar{g}_i$ exceeds the standard
threshold $\tau_{\mathrm{dens}}$:
$\mathcal{P}=\{i: M_i=1,\;\bar{g}_i\geq\tau_{\mathrm{dens}}\}$.

\paragraph{Finding the historical source.}
For a candidate $i$ projected at $\mathbf{p}_i^v$ in view $v$, the
motion vector of its block gives the reference position in frame
$t$:
\begin{equation}
\mathbf{p}_{i,\mathrm{ref}}^{v}=\mathbf{p}_i^{v}+\mathbf{m}_i^{v}.
\label{eq:ref_pos}
\end{equation}
We collect verified Gaussians in $\mathcal{G}_t$ whose projections lie
near these reference positions as source candidates $\mathcal{N}_i$.
For each $j\in\mathcal{N}_i$, we check two things in every view
$v\in\mathcal{V}_{ij}$ where both a reference position and a verified
motion are available: whether $j$ was at the reference position in
frame $t$, and whether $j$, after moving by its verified motion, lands
on the candidate in frame $t{+}1$:
\begin{equation}
\begin{aligned}
E_{ij}
&= \frac{1}{|\mathcal{V}_{ij}|}
   \sum_{v\in\mathcal{V}_{ij}}
   \Bigl(
   \bigl\|\pi_v(\boldsymbol{\mu}_j)
   - \mathbf{p}_{i,\mathrm{ref}}^v\bigr\|_2^2 \\
&\qquad\quad
   + \lambda_m
   \bigl\|\pi_v(\boldsymbol{\mu}_j
   + \mathbf{u}_j^{\mathrm{codec}})
   - \mathbf{p}_i^v\bigr\|_2^2
   \Bigr).
\end{aligned}
\label{eq:assoc}
\end{equation}
We take the source $j^{\ast}=\arg\min_{j}E_{ij}$ and accept it only
if $|\mathcal{V}_{ij^\ast}|\geq 2$ and both terms are below their
thresholds.

\paragraph{Initializing new Gaussians.}
If a source is found, new Gaussians are placed around its
motion-propagated position:
\begin{equation}
\boldsymbol{\mu}_{n}^{\mathrm{new}}
=
\boldsymbol{\mu}_{j^\ast}
+
\mathbf{u}_{j^\ast}^{\mathrm{codec}}
+
\boldsymbol{\delta}_{n},
\label{eq:new_gaussian}
\end{equation}
where $\boldsymbol{\delta}_{n}$ is the offset of the $n$-th child given
by the standard clone/split rule based on the scale and orientation of
$j^\ast$. All other attributes are inherited from $j^\ast$.
If no source is accepted, we fall back to standard clone/split from
the candidate $i$.

\subsection{Per-Frame Optimization}
\label{sec:optim}

We optimize the scene on the incoming images, using the
three decisions above as initialization and constraints.

\paragraph{Parameter update.}
Each Gaussian starts from its codec displacement and learns a small
gated residual:
\begin{equation}
\boldsymbol{\mu}_i^{t+1}
=
\boldsymbol{\mu}_i^{t}
+
\mathbf{u}_i^{\mathrm{codec}}
+
g_i\,\Delta\boldsymbol{\mu}_i,
\label{eq:position}
\end{equation}
where $\Delta\boldsymbol{\mu}_i$ is a zero-initialized residual and
$g_i\in[0,1]$ is a learnable gate following
QUEEN~\cite{girish2024}. Gates are initialized high for Gaussians in
the update set and low otherwise, so that stable regions stay nearly
fixed. Color, opacity, and scale residuals are applied only to the
update set, and rotation residuals are attenuated outside it.

\paragraph{Objective.}
We minimize
\begin{equation}
\mathcal{L}
=
\mathcal{L}_{\mathrm{rgb}}
+
\lambda_g\mathcal{L}_{\mathrm{gate}}
+
\lambda_a\mathcal{L}_{\mathrm{static}},
\label{eq:loss}
\end{equation}
where $\mathcal{L}_{\mathrm{rgb}}$ combines L1 and D-SSIM
losses~\cite{kerbl2023}, $\mathcal{L}_{\mathrm{gate}}$ encourages
sparse gates, and $\mathcal{L}_{\mathrm{static}}$ penalizes position
residuals outside the update set. Densification
(Sec.~\ref{sec:where}) runs at scheduled iterations. After
optimization, the updated Gaussians together with the retained new
ones form $\mathcal{G}_{t+1}$, which serves as the starting point for
the next frame.
\section{Experiments}
\label{sec:experiments}

\subsection{Experimental Setup}
\label{sec:exp_setup}

\subsubsection{Datasets.}
Following prior online reconstruction protocols
~\cite{girish2024,lee2026}, we evaluate CodecSplat
on N3DV~\cite{li2022n3dv} and Meet Room~\cite{streamrf}, containing six and three
dynamic scenes captured by 20 and 13 cameras,
respectively. Each sequence contains 300 frames
at 30 FPS. In the main experiments, we use the video bitstreams as provided by the datasets. The central view is held out for
evaluation, and the remaining views are used
for reconstruction, following the original
image resolutions and data splits.

\subsubsection{Baselines and Implementation.}
We compare against StreamRF, 3DGStream, QUEEN,
HiCoM, 4DGC, and MoRGS. The comparison excludes IGS~\cite{yan2025igs} because it pretrains its motion
network on four other N3DV scenes, and OR2~\cite{yun2025or2} because its reported
scores are for the reconstruction methods it augments. Baseline reconstruction
quality is adopted from published comparisons,
primarily MoRGS~\cite{lee2026}. Following
QUEEN~\cite{girish2024}, training time and rendering
FPS are measured on a single NVIDIA A100 GPU.
CodecSplat initializes the Gaussian scene from
the first frame and incrementally updates it
using H.264/AVC coding evidence by default.
Further implementation details are provided
in the supplementary material.

\subsubsection{Metrics.}
We report PSNR, SSIM~\cite{1284395}, and LPIPS~\cite{zhang2018unreasonableeffectivenessdeepfeatures} for novel-view
synthesis, together with average per-frame
training time and rendering FPS. Quality metrics
are averaged over 300 frames and then across
scenes. Training time follows the QUEEN protocol
and includes initial-frame reconstruction.

\subsection{Quantitative Comparisons}
\label{sec:quantitative}

\noindent\textbf{Results on N3DV.}

\begin{table}[t]
\centering
\caption{
Quantitative comparison on N3DV.
Baseline reconstruction-quality results are adopted from published comparisons.
}
\label{tab:n3dv}
\resizebox{\columnwidth}{!}{
\begin{tabular}{lccccc}
\toprule
 Method
& PSNR$\uparrow$
& SSIM$\uparrow$
& LPIPS$\downarrow$
& Training(sec.)$\downarrow$& Render$\uparrow$\\
\midrule
StreamRF       & 30.68 & --    & --    & 15  & 8.3 \\
3DGStream      & 31.67 & --    & --    & 12  & 215 \\
 HiCoM          & 31.17 & --    & --    & 11  & 253 \\
 QUEEN-l        & 32.19 & 0.946 & 0.136 & 7.9 & 248 \\
 4DGC           & 31.58 & 0.943 & --    & 50  & 168 \\
 MoRGS-l        & 32.53 & 0.950 & 0.118 & 8.5 & 176 \\
\bottomrule
 {CodecSplat (ours)}& 33.31 & 0.954 & 0.115 & 3.9 & 284 \\
\bottomrule
\end{tabular}
}
\end{table}

As shown in Table~\ref{tab:n3dv}, CodecSplat
achieves the best reconstruction quality among
the compared online methods, improving PSNR
over MoRGS-l by 0.78 dB while reducing
per-frame training time by 54.1\%.

This quality-efficiency advantage is consistent
with our design: codec prediction errors
identify where adaptation is needed, while
geometrically verified motion provides
effective initialization without additional
learned optical-flow inference. Consequently,
the limited online optimization budget can
be focused on relevant scene changes rather
than repeatedly estimating motion from scratch.

\noindent\textbf{Results on Meet Room.}

\begin{table}[t]
\centering
\caption{
Quantitative comparison on Meet Room.
Baseline reconstruction-quality results are adopted from published comparisons.
}
\label{tab:meetroom}
\resizebox{\columnwidth}{!}{
\begin{tabular}{lccccc}
\toprule
Method
& PSNR$\uparrow$& SSIM$\uparrow$& LPIPS$\downarrow$& Training(sec.)$\downarrow$& Render$\uparrow$\\
\midrule
3DGStream         & 30.79 & --    & --    & 8.6& 275\\
QUEEN-l & 29.47 & 0.946 & 0.185 & 4.3& 317 \\
HiCoM             & 26.73 & --    & --    & 13.4& 243\\
4DGC              & 28.08 & 0.922 & --    & 42.1& 197\\
MoRGS             & 31.79 & 0.957 & 0.152 & 6.2& 294\\
\midrule
\textbf{CodecSplat (ours)}
                  & 32.11 & 0.962 & 0.148 & 2.2& 346 \\
\bottomrule
\end{tabular}
}
\end{table}

CodecSplat maintains its advantage on Meet Room
(Table~\ref{tab:meetroom}), achieving higher
reconstruction quality than MoRGS while
reducing per-frame training time by 64.5\%.
This suggests that codec-derived guidance
remains effective across different dynamic
scenes and camera configurations.

The supplementary material includes per-scene metrics, frame-wise PSNR curves,
rendered videos, and a detailed comparison of per-frame runtimes


\subsection{Qualitative Comparisons}
\begin{figure*}[t]
    \centering
    \includegraphics[width=\textwidth]
    {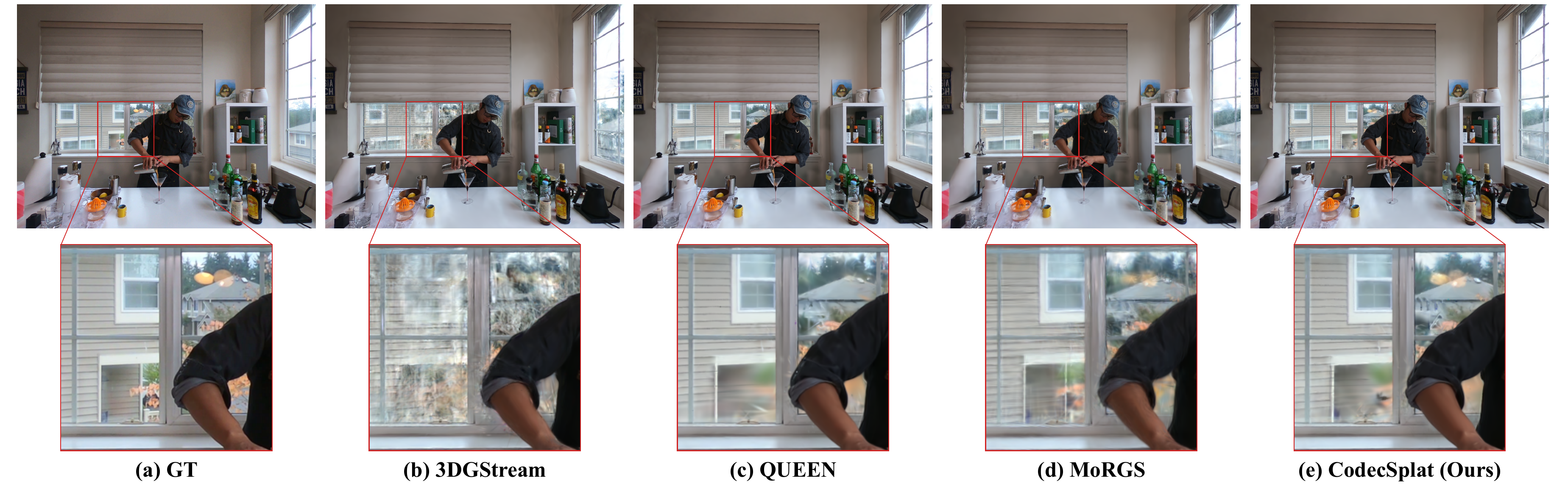}
    \caption{
    Qualitative comparison on the \textit{coffee martini}
    scene of N3DV.
    }
    \label{fig:n3dv_comparison}
\end{figure*}

\begin{figure*}[t]
    \centering
    \includegraphics[width=\textwidth]
    {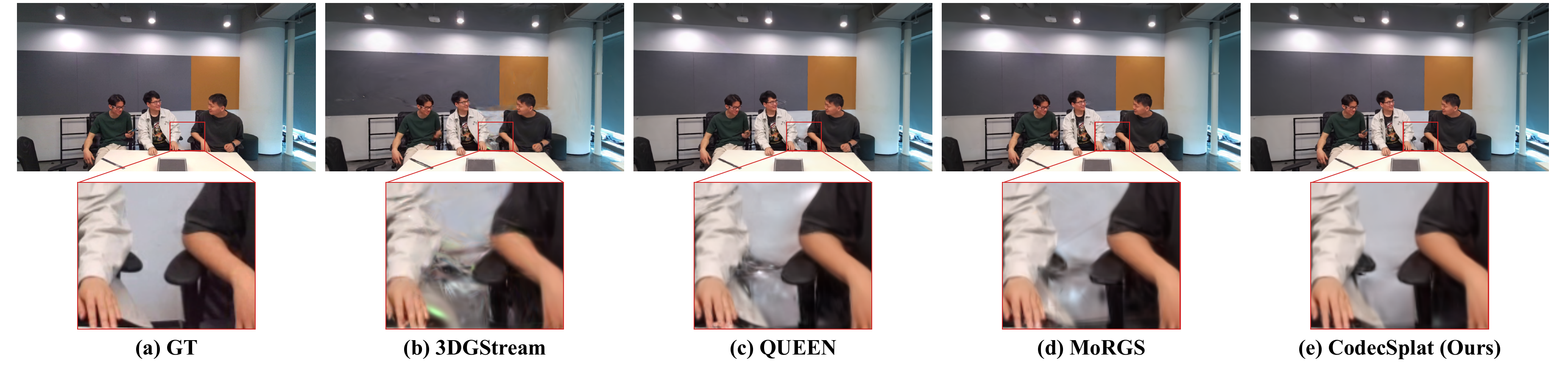}
    \caption{
    Qualitative comparison on the \textit{discussion}
    scene of Meet Room. 
    }
    \label{fig:meetroom_discussion}
\end{figure*}

Figures 2 and 3 compare novel-view renderings on N3DV and Meet Room, respectively, using the same timestamp and held-out view for all methods in each example. CodecSplat produces well-defined arm boundaries while preserving nearby background details, such as the window behind the moving subject in N3DV. These results are consistent with the design of our update allocation and motion initialization: codec-driven selection concentrates updates in regions that need to change, while cross-view verification suppresses spurious displacements in static regions. Preserving background Gaussians during successive online updates helps limit drift and rendering artifacts when moving foreground objects repeatedly occlude and reveal the same background.

\subsection{Ablation Studies}
\label{sec:ablation}

We conduct ablations on N3DV to examine
the three sequential decisions of CodecSplat:
where to update, how to move, and where to
initialize new Gaussians. All variants follow
the same reconstruction protocol.

\subsubsection{Overall Component Analysis}

Table~\ref{tab:ablation_overall} starts from a baseline that updates all Gaussians. Adding the three components in sequence improves PSNR by 1.95 dB.

Codec-driven allocation provides the largest
initial improvement by focusing updates on
regions poorly explained by previous frames.
Verified motion further improves the
initialization of existing Gaussians, while
reference-aware densification uses these
reliable displacements to initialize new
structure from historical observations.

The consistent gains support the complementary
roles of the three update decisions.


\begin{table}[t]
\centering
\caption{
Ablation studies on the three main components
of CodecSplat on N3DV.
}
\label{tab:ablation_overall}

\setlength{\tabcolsep}{6pt}
\renewcommand{\arraystretch}{1.15}

\resizebox{\columnwidth}{!}{%
\begin{tabular}{lccc|cccc}
\toprule

\multirow{2}{*}{\textbf{ID}}
& \multirow{2}{*}{\shortstack{Codec-Driven\\Allocation}}
& \multirow{2}{*}{\shortstack{Verified Motion\\Initialization}}
& \multirow{2}{*}{\shortstack{Reference-Aware\\Densification}}
& \multicolumn{4}{c}{\textbf{N3DV}} \\

\cmidrule(lr){5-8}

& & &
& PSNR$\uparrow$
& SSIM$\uparrow$
& Storage (MB)$\downarrow$
& Training (s)$\downarrow$ \\

\midrule

(a)
& 
& 
&
& 31.36
& 0.928
& 47.5
& 3.2 \\

(b)
& $\checkmark$
&
&
& 32.81
& 0.937
& 8.7
& 3.2 \\

(c)
& $\checkmark$
& $\checkmark$
&
& 33.01
& 0.946
& 8.3
& 3.5 \\

\midrule

\textbf{Full}
& $\checkmark$
& $\checkmark$
& $\checkmark$
& \textbf{33.31}
& \textbf{0.954}
& \textbf{8.2}
& 3.9 \\

\bottomrule
\end{tabular}%
}
\end{table}

\subsubsection{Comparison of Gaussian Update
Guidance Strategies}

\begin{figure*}[t]
    \centering
    \begin{subfigure}[t]{0.245\textwidth}
        \centering
        \includegraphics[width=\linewidth]{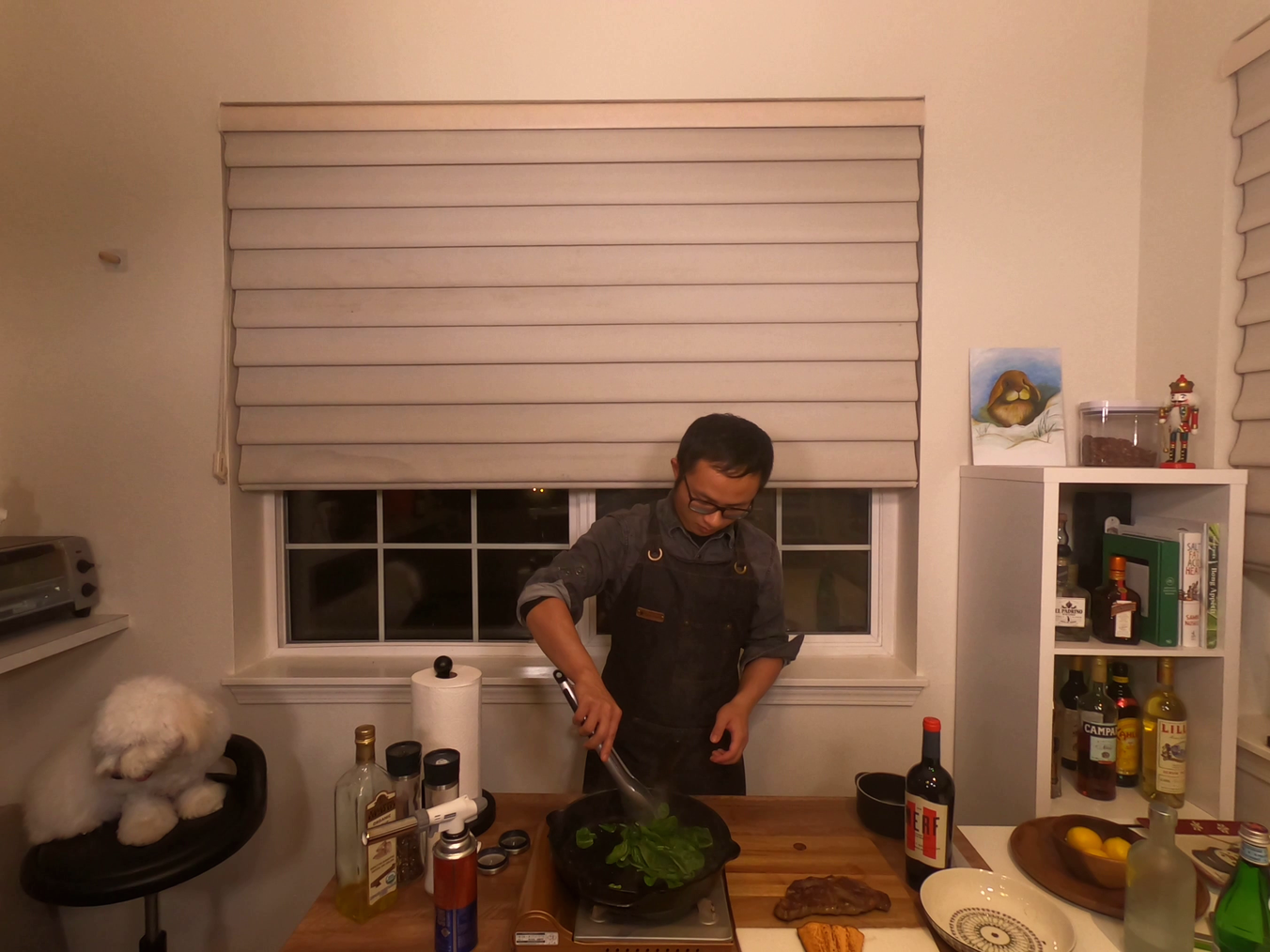}
        \caption{Input RGB}
    \end{subfigure}
    \hfill
    \begin{subfigure}[t]{0.245\textwidth}
        \centering
        \includegraphics[width=\linewidth]{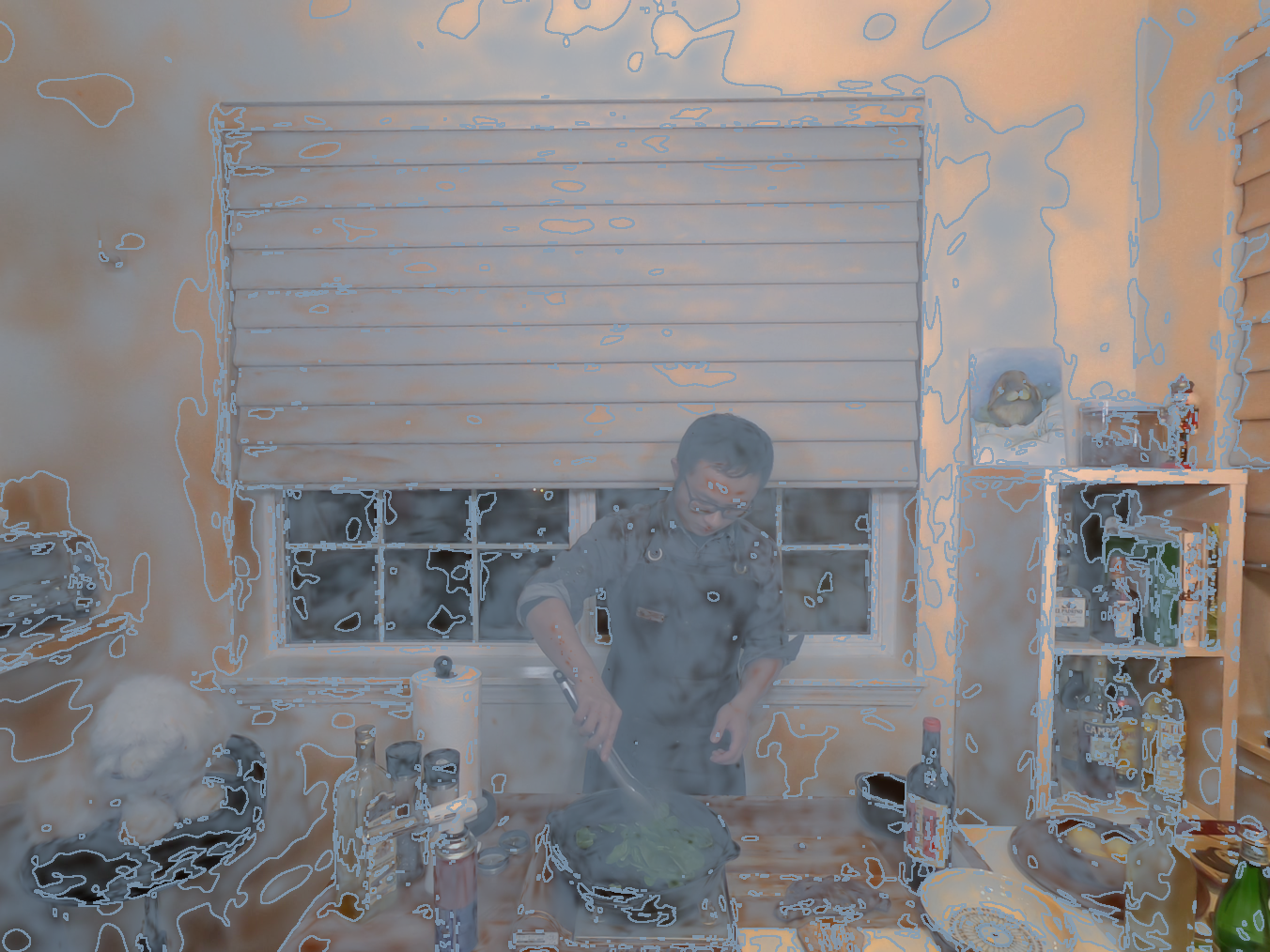}
        \caption{QUEEN}
    \end{subfigure}
    \hfill
    \begin{subfigure}[t]{0.245\textwidth}
        \centering
        \includegraphics[width=\linewidth]{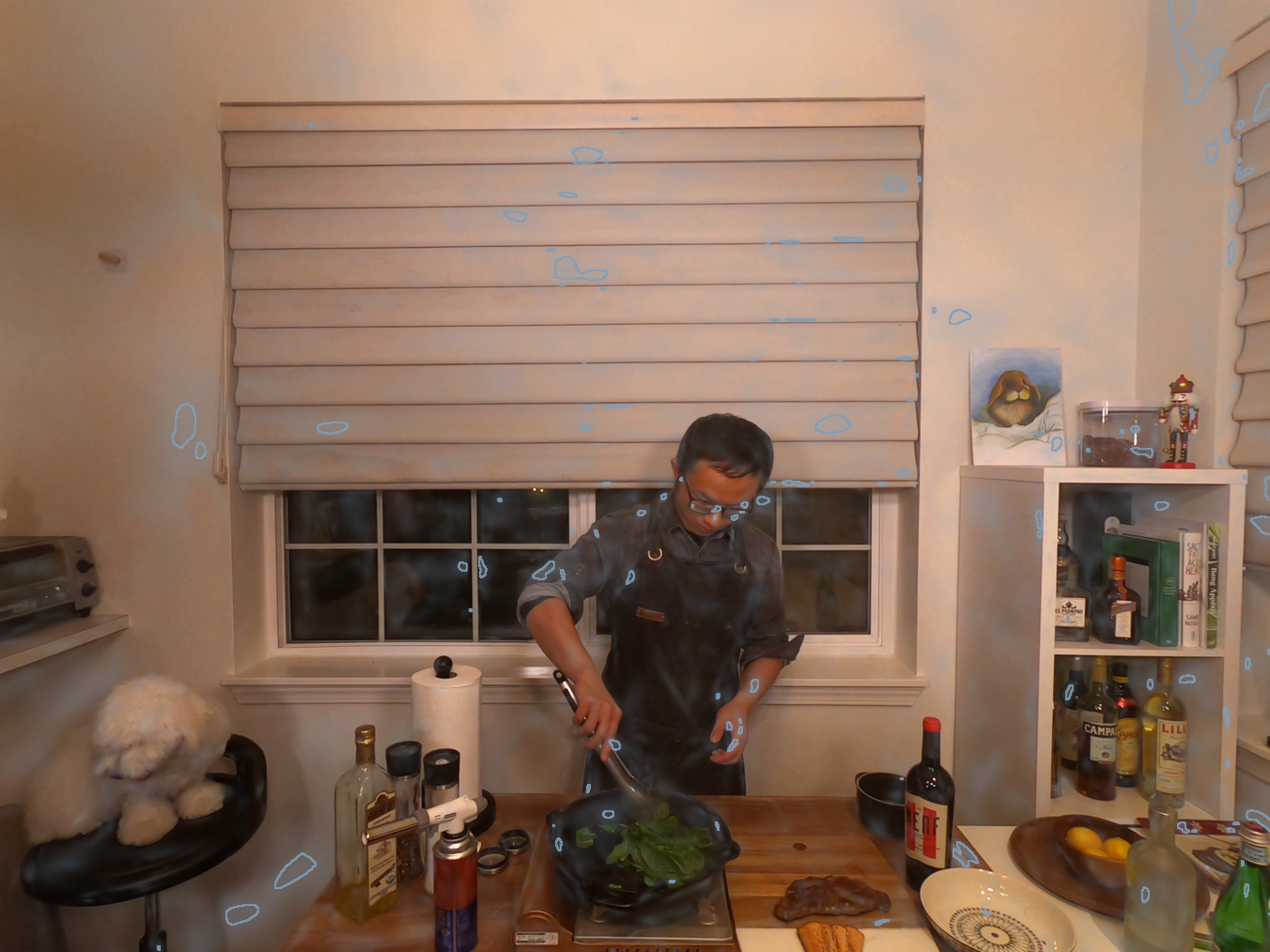}
        \caption{MoRGS}
    \end{subfigure}
    \hfill
    \begin{subfigure}[t]{0.245\textwidth}
        \centering
        \includegraphics[width=\linewidth]{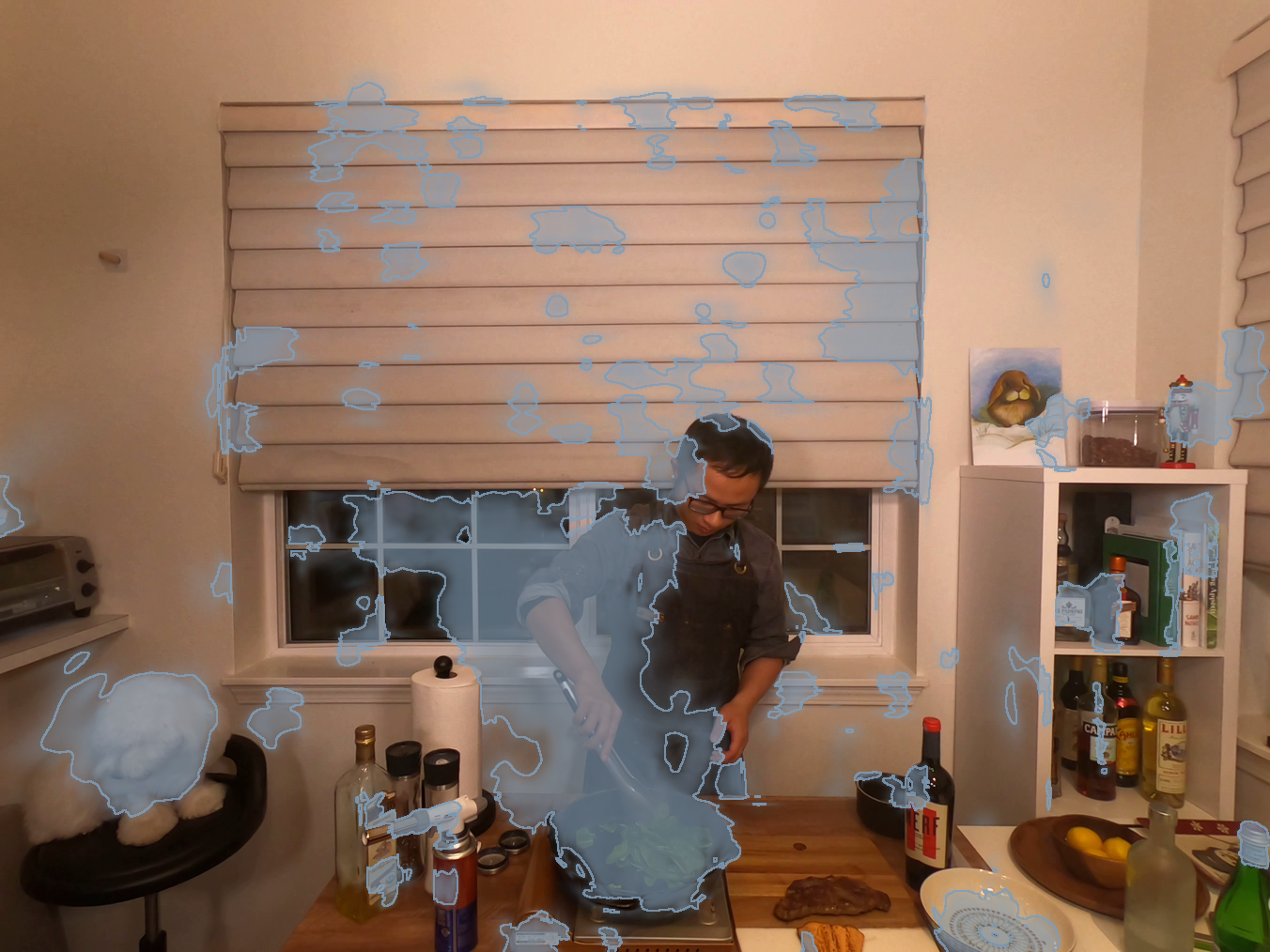}
        \caption{CodecSplat (Ours)}
    \end{subfigure}

    \caption{
    Visualization of Gaussian update selection on N3DV.
    We visualize the top 20\% Gaussians ranked by the
    update guidance scores of QUEEN, MoRGS, and CodecSplat,
    respectively, under the same selection budget.
    }
    \label{fig:update_guidance_vis}
\end{figure*}

We compare random, gradient, optical-flow, and codec guidance by varying only the update mask, with motion initialization and reference-aware densification enabled throughout. Figure~\ref{fig:update_guidance_vis} compares the spatial distribution of the selected Gaussians under the same top-20\% selection budget. QUEEN's gradient guidance produces a broad selection that covers much of the visible background. MoRGS's flow guidance highlights only scattered parts of the moving regions in this view, with some selections on the background. CodecSplat more closely follows the moving arm and the dog in the lower-left corner while leaving much of the static background unselected. This concentrates the available update budget on regions that require motion reconstruction and helps preserve stable background structure.

As shown in Table~\ref{tab:ablation_update_guidance},
codec-derived guidance outperforms the
alternative selection strategies.
Combining prediction errors with coding modes
further improves PSNR by 0.27 dB over
prediction-error-only guidance.

The two signals capture complementary evidence:
prediction errors reveal regions that previous
frames fail to explain, while coding modes
indicate where temporal prediction is unreliable.
Together with cross-view nomination, they
prioritize Gaussians requiring adaptation,
without additional learned optical-flow inference.

\begin{table}[t]
\centering
\caption{
Comparison of Gaussian update guidance strategies
on N3DV.
}
\label{tab:ablation_update_guidance}

\setlength{\tabcolsep}{4pt}
\renewcommand{\arraystretch}{1.1}

\resizebox{\columnwidth}{!}{%
\begin{tabular}{l|ccc}
\toprule
\textbf{Update Guidance}
& PSNR$\uparrow$
& SSIM$\uparrow$
& Time (s)$\downarrow$ \\
\midrule

Random
& 31.76 & 0.936 & \textbf{3.8} \\

QUEEN (Gradient)
& 32.67 & 0.942 & 4.7 \\

MoRGS (Optical Flow)
& 32.95 & 0.947 & 5.2 \\

Codec (Prediction Error)
& 33.04 & 0.950 & \textbf{3.8} \\

\midrule
\textbf{Codec (Error + Mode)}
& \textbf{33.31}
& \textbf{0.954}
& 3.9 \\

\bottomrule
\end{tabular}%
}
\end{table}

\subsubsection{Multi-View Verified Motion Initialization}


We ablate motion initialization for existing Gaussians by progressively adding motion lifting, reliability weighting, and geometric filtering. All variants retain reference-aware densification with geometrically verified source motion.

Table~\ref{tab:ablation_motion}
evaluates the progressive contribution
of codec motion vectors, reliability
weighting, and cross-view verification.

Without codec-based motion initialization,
the model achieves 33.04 dB PSNR.
Directly incorporating codec motion
vectors improves PSNR to 33.17 dB,
demonstrating that block-level motion
provides a useful initialization cue.

Introducing prediction-reliability
weighting further improves PSNR to
33.23 dB, indicating that not all
codec motion observations should
contribute equally.

Finally, cross-view geometric verification
increases PSNR to 33.31 dB and SSIM
to 0.954.

These results highlight the importance
of treating codec motion vectors as
candidate correspondences rather than
ground-truth scene motion. Reliability
weighting reduces the influence of
poor temporal predictions, while
geometric verification suppresses
inconsistent motion observations
across camera views.

\begin{table}[t]
\centering
\caption{
Ablation of multi-view verified motion initialization
on N3DV.
}
\label{tab:ablation_motion}

\setlength{\tabcolsep}{4pt}
\renewcommand{\arraystretch}{1.15}

\resizebox{\columnwidth}{!}{%
\begin{tabular}{lccc|ccc}
\toprule

\multirow{2}{*}{\textbf{ID}}
& \multirow{2}{*}{Motion}
& \multirow{2}{*}{Reliability}
& \multirow{2}{*}{Geometry}
& \multicolumn{3}{c}{\textbf{N3DV}} \\

\cmidrule(lr){5-7}

& & &
& PSNR$\uparrow$
& SSIM$\uparrow$
& Training (s)$\downarrow$ \\

\midrule

(a)
&
&
&
& 33.04
& 0.941
& \textbf{3.6} \\

(b)
& $\checkmark$
&
&
& 33.17
& 0.944
& 3.8 \\

(c)
& $\checkmark$
& $\checkmark$
&
& 33.23
& 0.946
& 3.8 \\

\midrule

\textbf{Full}
& $\checkmark$
& $\checkmark$
& $\checkmark$
& \textbf{33.31}
& \textbf{0.954}
& 3.9 \\

\bottomrule
\end{tabular}%
}
\end{table}

\noindent\textbf{Visualization of Geometric Verification.}

\begin{figure}[t]
    \centering
    \begin{subfigure}[t]{0.49\columnwidth}
        \centering
        \includegraphics[width=\linewidth]
        {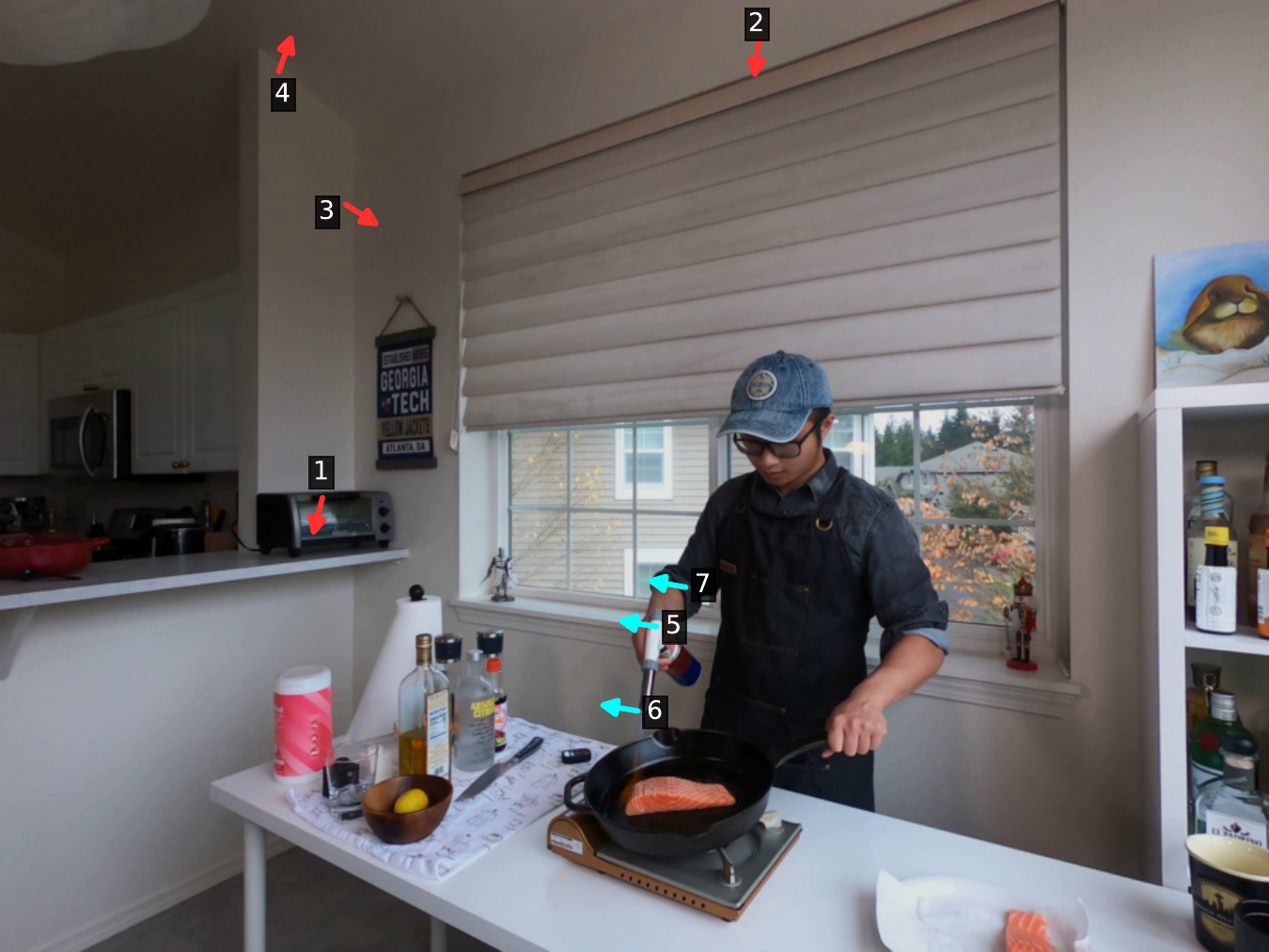}
        \caption{Before verification.}
    \end{subfigure}
    \hfill
    \begin{subfigure}[t]{0.49\columnwidth}
        \centering
        \includegraphics[width=\linewidth]
        {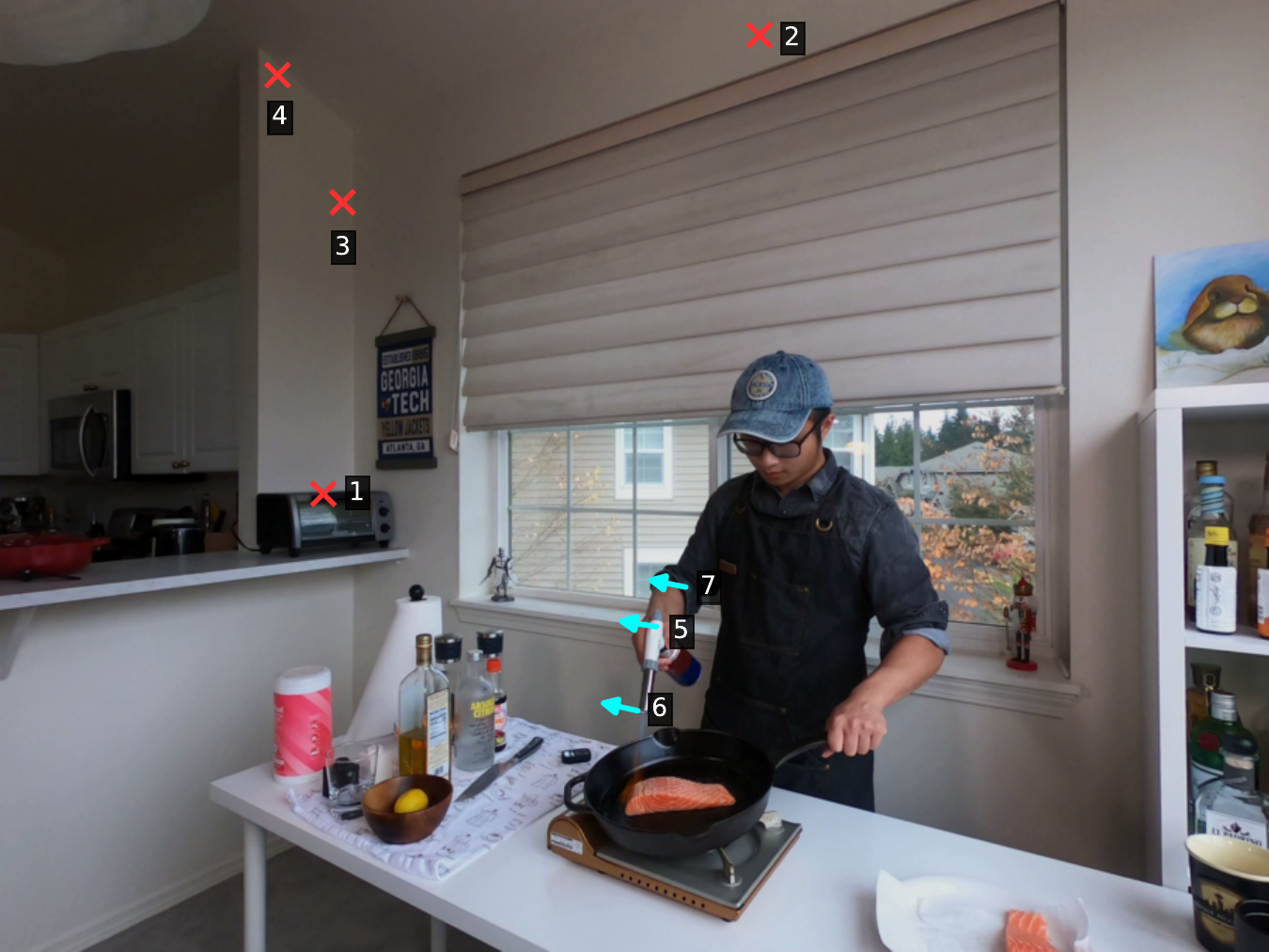}
        \caption{After verification.}
    \end{subfigure}

    \caption{Visualization of multi-view verified motion initialization.}
    \label{fig:motion_verification_vis}
\end{figure}

Figure~\ref{fig:motion_verification_vis}
shows how cross-view geometric verification changes the codec-derived Gaussian displacements. Before verification, some Gaussians on the static background receive nonzero displacements (arrows 1–4), which can arise from block-based codec prediction or subtle changes in background appearance. Verification rejects motion observations that are inconsistent across views, suppressing these spurious displacements and helping preserve the background. The displacements associated with the moving arm and torch are largely retained (arrows 5–7).

CodecSplat applies the retained displacements to the Gaussian positions before photometric optimization. This gives moving Gaussians a starting position that already accounts for part of their motion, reducing the displacement that the optimizer must recover within a limited iteration budget. As shown in Table 5, adding geometric verification raises PSNR from 33.23 to 33.31 dB and SSIM from 0.946 to 0.954.

\subsubsection{Codec Reference-Aware Gaussian Densification}


We compare current-frame clone/split with historical-source initialization using no propagation, unverified propagation, or geometrically verified propagation. All variants use the same verified motion initialization for existing Gaussians, candidate-selection rules, and Gaussian addition budgets.

\begin{table}[t]
\centering
\caption{
Ablation of reference-aware Gaussian densification
on N3DV.
}
\label{tab:ablation_reference}

\setlength{\tabcolsep}{4pt}
\renewcommand{\arraystretch}{1.1}

\resizebox{\columnwidth}{!}{%
\begin{tabular}{l|ccc}
\toprule
{Densification Strategy}
& PSNR$\uparrow$
& SSIM$\uparrow$
& Time (s)$\downarrow$ \\
\midrule

Current-Frame Clone/Split
& 33.01 & 0.946 & \textbf{3.5} \\

Reference (No Motion)
& 33.18 & 0.948 & 3.7 \\

Reference (Unverified)
& 32.76 & 0.943 & 3.8 \\

\midrule
\textbf{Reference (Verified)}
& \textbf{33.31}
& \textbf{0.954}
& 3.9 \\

\bottomrule
\end{tabular}%
}
\end{table}



Table~\ref{tab:ablation_reference} shows that reference-based
initialization without source propagation improves PSNR by 0.17~dB
over current-frame clone/split, indicating that historical positions
provide useful initialization for new Gaussians. Verified source
propagation improves PSNR by 0.13~dB over no propagation and by
0.55~dB over unverified propagation, suggesting that filtering
inconsistent motion helps place new Gaussians more accurately.
In the full model, we use historical initialization when a source
passes the reference and motion consistency checks. This covers
31\% of densification candidates on N3DV, with current-frame
clone/split used for the rest.

\subsection{Robustness across Video Coding Standards}
\label{sec:codec_robustness}

To test whether CodecSplat depends on a specific video coding standard,
we evaluate it on N3DV using the dataset-provided H.264/AVC bitstreams
and their H.265/HEVC and AV1 transcodes.
Table~\ref{tab:codec_robustness} shows similar reconstruction quality
and per-frame training times across the three tested configurations,
with further ablations on GOP structure, bitrate, and QP in the supplement.

\begin{table}[t]
\centering
\caption{
Reconstruction performance under different
video coding standards on N3DV.
}
\label{tab:codec_robustness}
\resizebox{\columnwidth}{!}{
\begin{tabular}{lcccc}
\toprule
Video Coding Standard
& PSNR$\uparrow$
& SSIM$\uparrow$
& LPIPS$\downarrow$
& Training(sec.)$\downarrow$\\
\midrule
H.264/AVC
& 33.312& 0.9537& 0.115& 3.93\\
H.265/HEVC
& 33.308& 0.9542& 0.115& 3.91\\
AV1
& 33.332& 0.954& 0.115& 3.84\\
\bottomrule
\end{tabular}
}
\end{table}



\subsection{Decoding Overhead}
\label{sec:decode}

We measure the cost of extracting coding information from H.264/AVC, H.265/HEVC, and AV1 bitstreams. For each codec, we decode the same bitstreams with and without extracting the prediction errors, coding modes, motion vectors, and reference information used by CodecSplat. As shown in Table~\ref{tab:overhead}, both modes output RGB, and extraction adds only 0.21--1.39~ms per camera frame across the three tested codecs.

\begin{table}[t]
\centering
\caption{Comparison of decoding times with and without coding information extraction across codecs (ms per camera frame).}
\label{tab:overhead}
\resizebox{\columnwidth}{!}{%
\begin{tabular}{lrrr}
\toprule
Video Coding Standard & RGB only & RGB + extraction & Overhead\\
\midrule
H.264/AVC & 8.17ms& 8.38ms& 0.21ms\\
H.265/HEVC & 12.88ms& 14.27ms& 1.39ms\\
AV1 & 19.59ms& 20.82ms& 1.23ms\\
\bottomrule
\end{tabular}
}
\end{table}
\section{Conclusion}

We presented CodecSplat, an online dynamic Gaussian reconstruction framework that reuses video-coding information to guide frame-by-frame scene updates. CodecSplat uses prediction errors and coding modes to allocate updates, lifts codec motion vectors into 3D through reliability-weighted multi-view verification, and initializes new Gaussians from motion-propagated historical references. Experiments on N3DV and Meet Room show improved reconstruction quality and reduced per-frame training time compared with the evaluated baselines. Ablation studies support the contribution of each component and highlight the value of verifying codec motion before using it for densification. Our results suggest that information already available during video decoding can serve as a useful prior for online dynamic scene reconstruction. Future work will investigate robustness under more challenging motion, camera configurations, and video-coding settings.
\section*{LLM Usage Statement}
ChatGPT was used to assist with language
editing and debugging of implementation code.
All generated suggestions were reviewed and
verified by the authors. The research ideas,
experimental design, and conclusions remain
the responsibility of the authors.
{
    \small
    \bibliographystyle{ieeenat_fullname}
    \bibliography{main}
}


\end{document}